\documentclass{article}
\usepackage{iclr2027_conference,times}
\iclrfinalcopy

\usepackage[utf8]{inputenc}
\usepackage[T1]{fontenc}
\usepackage{url}
\usepackage{booktabs}
\usepackage{amsfonts}
\usepackage{microtype}
\usepackage{amsmath}
\usepackage[table]{xcolor}
\usepackage{caption}
\usepackage{graphicx}
\usepackage[skins]{tcolorbox}
\usepackage{enumitem}
\usepackage{amssymb}
\usepackage{algorithm}
\usepackage{algpseudocode}

\title{Faster, Lighter, Better: Compressed Earth Observation Foundation Models}

\author{\textbf{Mengting Ai}$^{1}$,
\textbf{Alice L. Fan}$^{1}$,
\textbf{Xinrui He}$^{1}$,
\textbf{Xinyu He}$^{1}$,
\textbf{Sirui Chen}$^{1}$,
\textbf{Yikun Han}$^{1}$, \\
\textbf{Maggie Zarekarizi}$^{2}$,
\textbf{Kommy Weldemariam}$^{2}$,
\textbf{Hanghang Tong}$^{1}$,
\textbf{Jingrui He}$^{1}$ \\[0.5em]
$^{1}$University of Illinois Urbana-Champaign
\quad $^{2}$Amazon \\
\texttt{mai10, jingrui@illinois.edu}
}

\newcommand{\method}{NewOrder}

\definecolor{LinkBlue}{HTML}{3B6EA8}
\definecolor{CiteGreen}{HTML}{39796B}

\usepackage[
    colorlinks=true,
    linkcolor=LinkBlue,
    citecolor=CiteGreen,
    urlcolor=LinkBlue
]{hyperref}

\providecommand{\best}[1]{\textbf{#1}}
\providecommand{\second}[1]{\underline{#1}}
\providecommand{\better}[1]{\textcolor{red}{\textit{#1}}}
\providecommand{\tightmidrule}{\noalign{\vskip 0.15ex}\hline\noalign{\vskip 0.15ex}}

\providecolor{TableHLS}{HTML}{4776D0}
\providecolor{TableDFC}{HTML}{368FC4}
\providecolor{TableMMEarth}{HTML}{2BA59A}
\providecolor{TableFBP}{HTML}{62A85A}
\colorlet{TableHLSHeader}{TableHLS!22}
\colorlet{TableHLSBody}{TableHLS!6}
\colorlet{TableDFCHeader}{TableDFC!22}
\colorlet{TableDFCBody}{TableDFC!6}
\colorlet{TableMMEarthHeader}{TableMMEarth!22}
\colorlet{TableMMEarthBody}{TableMMEarth!6}
\colorlet{TableFBPHeader}{TableFBP!22}
\colorlet{TableFBPBody}{TableFBP!6}
\providecolor{DeltaBackground}{HTML}{F0F3F5}
\providecolor{DeltaPositive}{HTML}{16704A}
\providecolor{DeltaNegative}{HTML}{B33A3A}

\begin{document}

\maketitle

\begin{abstract}
Earth observation foundation models (EOFMs) support diverse geospatial tasks, but adapting and deploying them could be computationally expensive. We introduce \method, a framework for structured pruning of EOFMs before full downstream fine-tuning. Structural importance can change as the pretrained encoder and a newly initialized decoder learn together, while heterogeneous EO data make importance estimates sensitive to the calibration inputs. \method\ addresses these challenges by combining output-sensitive scoring, progressive pruning, and representative calibration. Across four encoders and four tasks, three-seed evaluation at approximately 50\% encoder compression gives the best mean performance among the compared pruning methods in 14 of 16 settings and exceeds the dense mean in 8. Accuracy gains are task-dependent: task averages improve on HLS and DFC2020, remain close on MMEarth, and decrease on Five-Billion-Pixels. Additionally, full efficiency profiling shows up to $1.73\times$ inference speedup, $1.72\times$ training-step speedup, and 33.4\% lower peak training memory. These findings suggest that deciding which pretrained structures to retain is an integral part of downstream adaptation, with potential benefits for both predictive performance and computational efficiency. The code can be found at \url{https://github.com/famous-blue-raincoat/Efficient_EOFM}.
\end{abstract}

\begin{figure}[h]
    \centering
    \vspace{-0.18in}
    \includegraphics[width=0.8\linewidth]{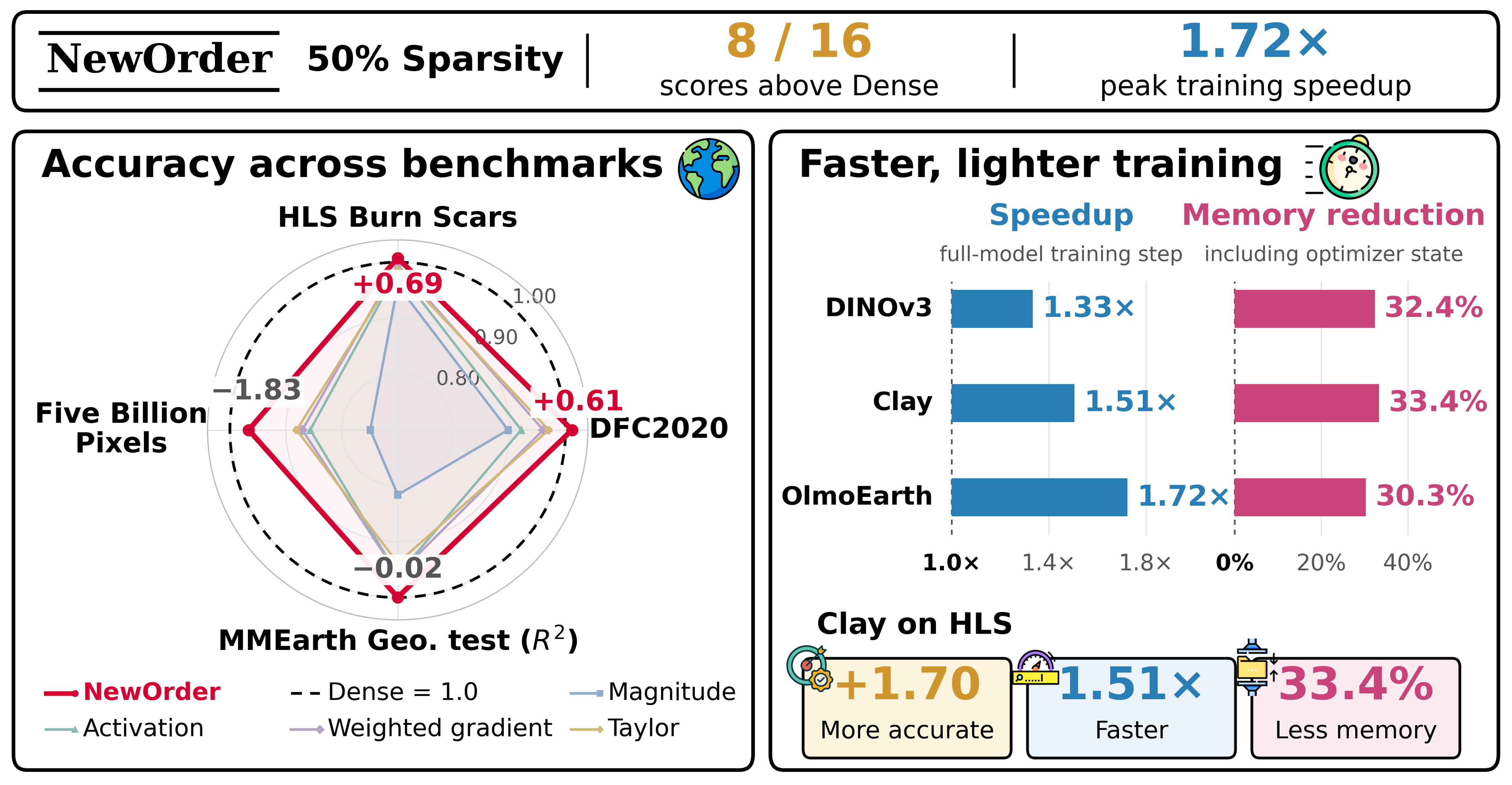}
    \vspace{-0.1in}
    \caption{Accuracy and efficiency at the 50\% sparsity. Left: task averages across four encoders, normalized by the dense average; annotations show absolute percentage-point differences. Right: full model training-step speedup and peak training-memory reduction on HLS Burn Scars. }
    \label{fig:teaser}
    \vspace{-0.1in}
\end{figure}

\begin{flushright}
\small
\textit{``I used to think that the day would never come.''}\\
--- New Order, \textit{True Faith} (1987)
\end{flushright}

\section{Introduction}

Understanding our rapidly changing planet increasingly depends on our ability to observe it at scale.
Earth observation (EO) provides reusable, spatially extensive measurements of wildfires, land-use change, ecosystem dynamics, and terrestrial carbon, supporting applications in climate science, environmental monitoring, and disaster response \citep{clay2025model,jakubik2023prithvi}.
The breadth and heterogeneity of these observations have made foundation models (FMs) a natural paradigm for EO: by pretraining on large geospatial data, EOFMs learn representations that transfer across sensors, regions, and downstream tasks \citep{jakubik2025terramind,herzog2025olmoearth,simeoni2025dinov3}.
Yet the large encoders that support this breadth also make downstream adaptation and deployment computationally demanding \citep{escofet2026pefteo,snyder2026dlrt}.
A pretrained EOFM is expected to accommodate diverse applications, whereas an individual downstream task may require only part of its capacity.
Compressing the model only after full fine-tuning reduces deployment cost but still incurs the cost of adapting the entire encoder \citep{barreiro2026simpler}.
We argue that adaptation should determine not only \textit{how} the pretrained model is updated, but also \textit{which pretrained structures should be retained} for the downstream task. Here, a pretrained structure is an attention head or MLP neuron in the released encoder, including the coupled Q/K/V/O or MLP up/down/gate projection parameters needed to remove it consistently. Decoder parameters are not pruned.

Structured pruning provides a natural solution because removing complete components produces physically smaller dense operators that remain compatible with standard accelerators
\citep{molchanov2017pruning,xia2022cofi,cheng2024surveypruning}.
Existing EO pruning methods, however, operate at different granularities or stages: prior works select modality-specific experts \citep{bi2025ringmoe}, remove entire Transformer layers before fine-tuning \citep{barreiro2026simpler}, or compress models after task-specific adaptation
\citep{said2026geopruning}.
To the best of our knowledge, we are the \emph{first} to study fine-grained head- and neuron-level
structured pruning of EOFMs {\em before} full downstream adaptation.

Pruning early allows most downstream optimization to run directly on the compact architecture, reducing both adaptation and deployment cost.
However, early pruning is substantially harder than pruning a task model whose representations have already stabilized.
The pretrained encoder needs to adapt jointly with a newly initialized decoder, so both the encoder's representations and the decoder's use of those representations change during training.
Structural importance is therefore \emph{evolving}, meaning that structures that appear unimportant at initialization can become important later, thus making a fixed initial ranking a suboptimal solution.
EO further complicates this estimation because downstream data span heterogeneous geographic and environmental conditions \citep{TONG2023178}.
Effective early pruning should therefore account for both the evolution of structural importance during adaptation and its variation across downstream conditions.

We introduce \method, a framework for fine-grained structured pruning during early adaptation of Earth observation foundation models.
\method\ measures the output sensitivity of dependency-coupled attention heads and MLP neurons on a representative calibration set, progressively removes low-scoring structures, and re-estimates their importance as the encoder and decoder adapt jointly.
We evaluate \method\ across four EOFMs: DINOv3, Clay,
OlmoEarth, and TerraMind, and four EO tasks spanning burn-scar segmentation, land-cover mapping,
and dense biomass regression.
As shown in Figure \ref{fig:teaser}, at a 50\% compression rate, \method\ reaches up to $1.72\times$ faster training, 33.4\% lower peak training memory, and outperforms their corresponding dense model in 8 of 16 settings.
On Clay--HLS, for example, the three-seed mean mIoU rises from 89.57 to 91.42, while profiling gives a $1.51\times$ training-step speedup and 33.4\% lower peak training memory. These results show that retaining the full pretrained encoder is not always necessary for the best downstream performance. The benefit depends on the task; the three-seed average is close to dense on MMEarth and lower on Five-Billion-Pixels.
Our main contributions are threefold:

\begin{itemize}[leftmargin=*,nosep]
    \item \textbf{Pruning before full EO adaptation.}
    To the best of our knowledge, \method\ is the \textit{first} framework for fine-grained structured pruning of EOFMs before full downstream adaptation, reframing pruning from post-hoc compression into the selective retention of pretrained structures during fine-tuning.

    \item \textbf{Adaptive pruning for heterogeneous EO data.}
    \method\ combines output-sensitive scoring, progressive re-estimation, and representative calibration
    so that structural decisions evolve with the downstream fine-tuning.

    \item \textbf{Measured efficiency with task-dependent accuracy.}
    Across four encoders and four tasks, \method\ achieves the best pruned result in 14 of 16 settings
    and exceeds the dense mean in 8 of them over three seeds while removing approximately half of the encoder parameters
    and delivering measured training, inference, and memory savings. Aggregate accuracy gains depend on the task.
\end{itemize}

\section{Proposed Method}
\label{sec:method}

\begin{figure}[t]
    \centering
    \includegraphics[width=1\linewidth]{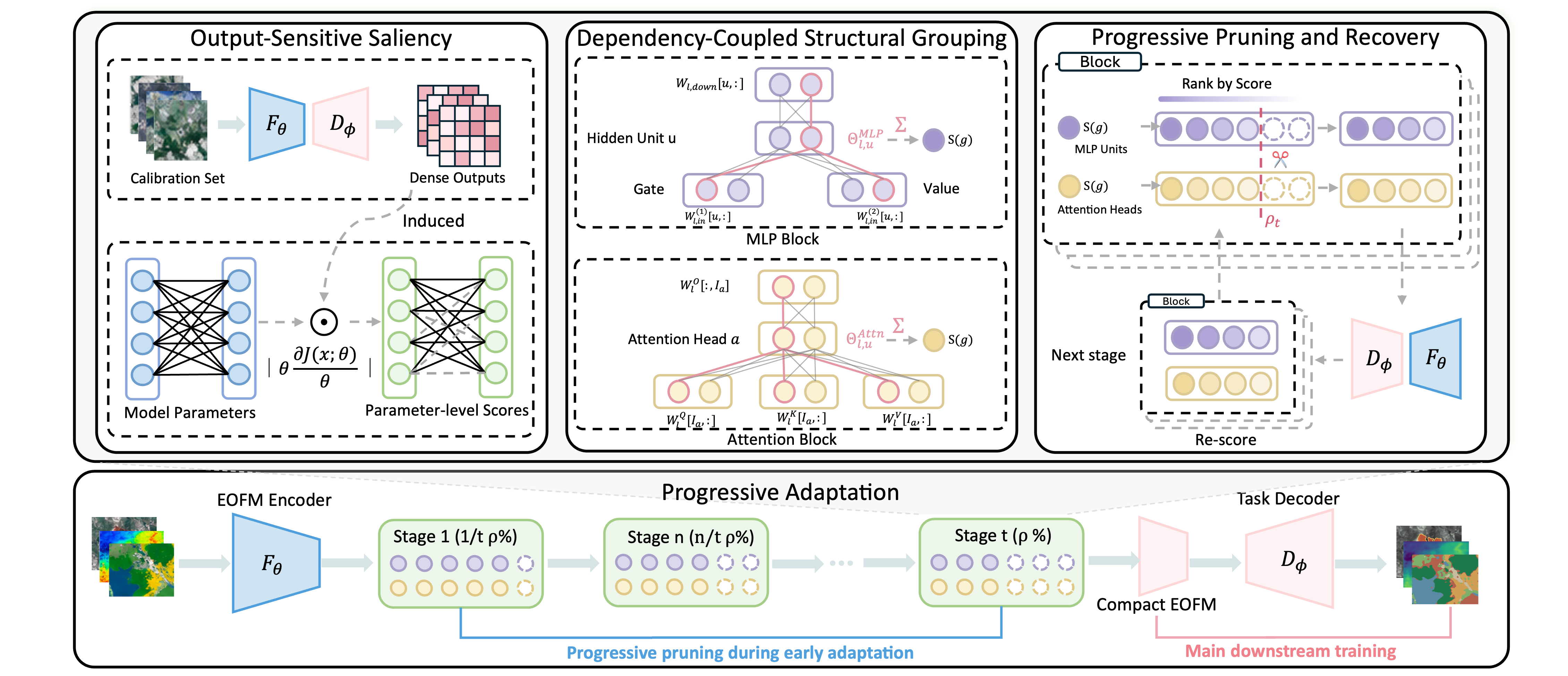}
    \vspace{-.2in}
    \caption{Overview of \method. Output sensitivities are aggregated over the parameters belonging to each attention head or MLP neuron. Successive stages physically remove low-scoring structures and update their importance after encoder--decoder adaptation. Calibration supplies inputs for scoring; recovery uses the supervised downstream training objective.}
    \label{fig:mainfig}
\end{figure}

\method\ progressively prunes a pretrained EO encoder during its joint adaptation with a newly initialized task decoder. We estimate the importance of grouped structures through their influence on the current model's outputs, using representative calibration images to cover diverse geographic conditions. As training changes how the decoder uses the encoder's features, \method\ updates these estimates and removes low-scoring structures. Figure~\ref{fig:mainfig} and Algorithm \ref{alg:neworder} illustrate this process.

\subsection{Problem setup}

We attach a randomly initialized task decoder to a pretrained EO encoder and train both on the downstream task. We write $f(x;\theta)$ for the full encoder--decoder model, with $\theta$ collecting its parameters. Only the encoder is pruned: we entirely remove the selected attention heads and MLP neurons while preserving the encoder's output interface to the decoder. We denote by $g$ the set of coupled encoder parameter indices belonging to one such head or neuron (Appendix~\ref{app:structural-groups}). Downstream optimization uses supervised labels; label-free scoring refers only to the importance objective below.

The target pruning ratio specifies how many heads and neurons to remove from each Transformer block. We apply the same ratio to both structure types in every block, subject to integer widths and retaining at least one of each. Methods compared at a given target therefore have the same final architecture dimensions. \method\ reaches these dimensions during early adaptation, without first training a dense task-specific model.

\subsection{Output-sensitive structural selection}
\label{sec:\method-score}

For a calibration image $x$, let $\Omega(x)$ denote its valid output locations. With segmentation logits $z_{p,c}(x;\theta)$ and scalar regression predictions $r_p(x;\theta)$, define
\begin{equation}
 J(x;\theta)=\frac{1}{|\Omega(x)|}\sum_{p\in\Omega(x)}
 \begin{cases}
  \max_c z_{p,c}(x;\theta), & \text{segmentation},\\
  r_p(x;\theta), & \text{regression}.
 \end{cases}
 \label{eq:output-response}
\end{equation}
We adapt NIRVANA's first-order criterion \citep{ai2026nirvanastructuredpruningreimagined} to dense prediction. The sensitivity of this label-free response to a multiplicative gate on encoder parameter $\theta_j$ is
\begin{equation}
 s_j(x)=\left|\theta_j\frac{\partial J(x;\theta)}{\partial\theta_j}\right|.
\end{equation}
Gradients are computed by backpropagation; label-free scoring does not mean gradient-free computation. Encoder--decoder adaptation between pruning stages uses the supervised task loss.

For each dependency-coupled head or neuron $g$, we sum parameter sensitivities and average over calibration images:
\begin{align}
 S(g)&=\frac{1}{|\mathcal C|}\sum_{x\in\mathcal C}\sum_{j\in g}s_j(x).
 \label{eq:\method-group-score}
\end{align}
Unlike this output response, a supervised loss weights sensitivity by the current prediction error. A confidently correct prediction can therefore have a small cross-entropy gradient despite depending strongly on a structure. Under heterogeneous EO conditions, loss-based rankings can become specific to the errors represented in a small calibration set. Our score remains task-dependent through the inputs and decoder while avoiding this error weighting. Representative calibration covers diverse conditions, and progressive re-estimation follows the jointly adapting encoder and decoder. The explicit loss-score comparison is in Appendix~\ref{app:neworder-method-agreement}; Section~\ref{sec:matched-scoring} evaluates scoring after sharing the other components.

\begingroup\color{black}
\begin{algorithm}[t]
\color{black}
\caption{\method: Structured Pruning during Early Adaptation}
\label{alg:neworder}
\small
\begin{algorithmic}[1]
\Require Pretrained encoder, training data $\mathcal D_{\mathrm{train}}$,
         target pruning ratio $\rho$, total training steps $K$,
         pruning steps $k_1,\ldots,k_T$

\State Initialize the task decoder and form $f(\cdot;\theta)$
\State $\mathcal C \gets
       \Call{CoverageSelect}{\mathcal D_{\mathrm{train}},32}$

\For{$t=1,\ldots,T$}
    \State Jointly train the current encoder and decoder
           until step $k_t$
    \State $\rho_t \gets (t/T)\rho$
    \State Compute scores for all surviving structures:
    \Statex \hspace{\algorithmicindent}
        $\displaystyle
        S(g) \gets \frac{1}{|\mathcal C|}
        \sum_{x\in\mathcal C}\sum_{j\in g}
        \left|\theta_j
        \frac{\partial J(x;\theta)}{\partial\theta_j}\right|$
    \For{each Transformer block}
        \State Rank surviving heads and neurons separately by $S(g)$
        \State Select the lowest-scoring structures to reach
               cumulative pruning ratio $\rho_t$
        \State Physically remove their coupled parameter slices
    \EndFor
\EndFor

\State Continue joint training of the compact encoder and decoder
       until step $K$
\State \Return Adapted compact model
\end{algorithmic}
\end{algorithm}
\endgroup

Each group contains all coupled slices needed to remove one encoder head or neuron: Q/K/V rows and output-projection columns for attention, or input rows and output columns for an MLP (both input branches for gated MLPs). Physical deletion produces smaller dense operators while preserving the residual width and decoder interface. Appendix~\ref{app:structural-groups} gives the exact slicing rules and first-order response interpretation.

\subsection{Progressive pruning and adaptation}
\label{sec:\method-progressive}

An initial ranking couples the pretrained encoder to a decoder that has not learned the task. To avoid committing all removals to that ranking, \method\ prunes gradually \citep{zhu2017prunepruneexploringefficacy}. Across $T$ stages, the cumulative removal fraction is
\begin{equation}
 \rho_t=\frac{t}{T}\rho,\qquad t=1,\ldots,T.
 \label{eq:progressive-schedule}
\end{equation}
At each stage, we recompute Equation~\ref{eq:\method-group-score} and remove the lowest-scoring surviving heads and neurons separately within each block until $\rho_t$ is reached. Between stages, supervised training updates both encoder and decoder, allowing recovery from removals and informing the next ranking. After reaching the target, training continues on the final compact model within the same adaptation budget.

\subsection{Representative calibration data}
\label{sec:\method-calibration}

For language models, OASIS \citep{ai-etal-2026-learning} shows that the value of a calibration example depends on the model and pruning algorithm. In EO, a small random sample can miss regional variations in the appearance of a single land-cover class.

We therefore select 32 training examples subject to terrain-category coverage. On Five-Billion-Pixels, the selected images collectively cover all 24 land-cover classes, including less frequent categories. Appendix~\ref{app:calibration} gives the coverage constraint. The budget depends on condition diversity rather than class count alone: one dense image can contain multiple classes, and the budget can increase if 32 examples cannot cover finer-grained distinctions.

\section{Experiments}
\label{sec:experiments}

In this section, we evaluate \method\ through comparisons with dense adaptation and alternative pruning methods, followed by efficiency results, ablation study and parameter sensitivity analysis.

\subsection{Experimental Setup}

\textbf{Pretrained Earth Foundation Models.}
We evaluate four released EOFMs with substantially different pretraining and input interfaces: DINOv3 \citep{simeoni2025dinov3}, Clay \citep{clay2025model}, OlmoEarth \citep{herzog2025olmoearth} and TerraMind \citep{jakubik2025terramind}. DINOv3 receives RGB input, while the remaining models use their released multispectral adapters and the compatible task bands. Table~\ref{tab:models-main} summarizes the model details.

\begin{table}[t]
\centering
\small
\caption{Released EOFM encoders used in the controlled study. Parameter counts include the encoder and input adapter but exclude the downstream decoder.}
\vspace{-.1in}
\label{tab:models-main}
\setlength{\tabcolsep}{4pt}
\begin{tabular}{lccccr}
\toprule
Encoder & Input & Blocks & MLP width & Heads & Params \\
\midrule
DINOv3 ViT-L & RGB & 24 & 4096 & $16{\times}64$ & 303.1M \\
Clay v1.5 & Multi. & 24 & 4096 & $16{\times}64$ & 311.4M \\
OlmoEarth v1-Large & Multi. & 24 & 4096 & $16{\times}64$ & 307.8M \\
TerraMind Base & Multi. & 12 & 2048 & $12{\times}64$ & 86.1M \\
\bottomrule
\end{tabular}
\vspace{-.2in}
\end{table}

\textbf{Downstream Tasks.} Our downstream evaluation spans three segmentation tasks and one dense regression task. HLS Burn Scars uses six-band Harmonized Landsat--Sentinel imagery for burn-scar mapping \citep{phillips2023hls}. DFC2020 evaluates eight-class land-cover segmentation from Sentinel-2 \citep{robinson2021dfc}. Five-Billion-Pixels contains Gaofen-2 imagery for 24-class high-resolution land-cover mapping \citep{TONG2023178}. MMEarth biomass is a dense above-ground biomass regression task; we report its geographically disjoint test split \citep{gordon2026mmearthbenchglobalmodeladaptation}. We use mean intersection over union (mIoU) for segmentation and pixel-level $R^2$ for biomass regression.

\textbf{Baselines and controlled protocol.}
We compare \method\ with magnitude pruning \citep{han2015deep}, activation-aware pruning \citep{sun2024wanda}, weighted gradient \citep{lee2019snip}, and group Taylor \citep{molchanov2017pruning}.
All methods target 50\% of both MLP units and attention heads within every Transformer block and retain at least one unit of each type. Data-dependent scoring uses 32 training examples. In the main comparison, Activation, weighted gradient, and Taylor use Random-32 and one-shot pruning, while \method\ uses Coverage-32 and progressive pruning. Section~\ref{sec:matched-scoring} and Appendix~\ref{app:matched-criteria} additionally match the schedule and calibration inputs.
Following the standard approach \citep{pmlr-v267-pauls25a}, every encoder is paired with the same newly initialized UPerNet decoder \citep{xiao2018upernet}. We optimize the complete encoder and decoder for 20 epochs using AdamW, cosine learning-rate decay, 10\% warmup, BF16 autocast on four NVIDIA H100 80GB GPUs. The encoder learning rate is one tenth of the decoder learning rate.
Checkpoints are selected only by the validation metric and the held-out test split is evaluated once. The main table reports mean $\pm$ standard deviation over three seeds. Unless stated otherwise, the original component ablations and diagnostic figures report single-run results. Full split, preprocessing, optimization, and calibration details are provided in Appendix~\ref{app:exp_setting}.

\subsection{Results and Analysis}

\begin{table*}[t]
\centering
\small
\caption{Main results across benchmarks and foundation models at a 50\% joint pruning target. Values are means with standard deviations over three seeds. \textbf{Bold} and \underline{underlined} values are the best and second-best pruned results. \better{Red italics} indicate a pruned result above its corresponding dense reference.}
\label{tab:result-final}
\vspace{-0.05in}
\begingroup
\setlength{\tabcolsep}{7pt}
\renewcommand{\arraystretch}{1.05}
\begin{tabular}{lccccc}
\toprule
\textbf{Method} & \textbf{DINOv3} & \textbf{Clay} & \textbf{OlmoEarth} & \textbf{TerraMind} & \textbf{Avg.} \\
\tightmidrule
\rowcolor{TableHLSHeader}\multicolumn{6}{l}{\textbf{HLS Burn Scars (mIoU, \%)}} \\
\rowcolor{TableHLSBody}Dense (unpruned) & 86.27\,{\scriptsize$\pm$0.43} & 89.57\,{\scriptsize$\pm$0.65} & 86.53\,{\scriptsize$\pm$0.78} & 90.85\,{\scriptsize$\pm$0.50} & 88.30 \\
\tightmidrule
\rowcolor{TableHLSBody}Magnitude & 75.48\,{\scriptsize$\pm$0.21} & 89.26\,{\scriptsize$\pm$1.11} & 84.46\,{\scriptsize$\pm$2.90} & 89.47\,{\scriptsize$\pm$0.80} & 84.67 \\
\rowcolor{TableHLSBody}Activation & 83.39\,{\scriptsize$\pm$0.27} & \better{89.58}\,{\scriptsize$\pm$0.64} & 86.04\,{\scriptsize$\pm$1.32} & \second{90.37}\,{\scriptsize$\pm$0.47} & 87.35 \\
\rowcolor{TableHLSBody}Weighted gradient & \second{83.83}\,{\scriptsize$\pm$1.00} & \better{90.46}\,{\scriptsize$\pm$0.83} & \best{\better{86.61}}\,{\scriptsize$\pm$0.59} & 90.17\,{\scriptsize$\pm$0.68} & \second{87.77} \\
\rowcolor{TableHLSBody}Taylor & 81.29\,{\scriptsize$\pm$0.62} & \second{\better{90.95}}\,{\scriptsize$\pm$0.47} & \second{\better{86.59}}\,{\scriptsize$\pm$0.58} & 89.34\,{\scriptsize$\pm$0.67} & 87.04 \\
\tightmidrule
\rowcolor{TableHLSBody}\textbf{\method{}} & \best{\better{86.70}}\,{\scriptsize$\pm$0.21} & \best{\better{91.42}}\,{\scriptsize$\pm$0.40} & 86.47\,{\scriptsize$\pm$0.23} & \best{\better{91.24}}\,{\scriptsize$\pm$0.66} & \best{\better{88.96}} \\
\tightmidrule
\rowcolor{TableDFCHeader}\multicolumn{6}{l}{\textbf{DFC2020 (mIoU, \%)}} \\
\rowcolor{TableDFCBody}Dense (unpruned) & 50.07\,{\scriptsize$\pm$0.36} & 51.25\,{\scriptsize$\pm$0.80} & 54.09\,{\scriptsize$\pm$0.53} & 53.33\,{\scriptsize$\pm$0.56} & 52.19 \\
\tightmidrule
\rowcolor{TableDFCBody}Magnitude & 40.56\,{\scriptsize$\pm$1.14} & \second{\better{52.08}}\,{\scriptsize$\pm$0.44} & \second{53.69}\,{\scriptsize$\pm$0.57} & 41.31\,{\scriptsize$\pm$2.27} & 46.91 \\
\rowcolor{TableDFCBody}Activation & 46.14\,{\scriptsize$\pm$4.12} & 50.94\,{\scriptsize$\pm$0.71} & \best{54.04}\,{\scriptsize$\pm$0.44} & 45.30\,{\scriptsize$\pm$3.74} & 49.11 \\
\rowcolor{TableDFCBody}Weighted gradient & 46.97\,{\scriptsize$\pm$1.12} & \better{51.45}\,{\scriptsize$\pm$0.80} & 53.37\,{\scriptsize$\pm$0.13} & \second{46.76}\,{\scriptsize$\pm$4.52} & \second{49.64} \\
\rowcolor{TableDFCBody}Taylor & \second{48.44}\,{\scriptsize$\pm$1.09} & 50.19\,{\scriptsize$\pm$1.31} & 51.62\,{\scriptsize$\pm$0.46} & 45.85\,{\scriptsize$\pm$6.81} & 49.02 \\
\tightmidrule
\rowcolor{TableDFCBody}\textbf{\method{}} & \best{\better{50.72}}\,{\scriptsize$\pm$0.33} & \best{\better{52.59}}\,{\scriptsize$\pm$1.02} & 53.63\,{\scriptsize$\pm$0.22} & \best{\better{55.13}}\,{\scriptsize$\pm$0.37} & \best{\better{53.02}} \\
\tightmidrule
\rowcolor{TableMMEarthHeader}\multicolumn{6}{l}{\textbf{MMEarth geographic-test ($R^2$, \%)}} \\
\rowcolor{TableMMEarthBody}Dense (unpruned) & 45.46\,{\scriptsize$\pm$1.58} & 43.47\,{\scriptsize$\pm$1.99} & 52.79\,{\scriptsize$\pm$0.11} & 53.70\,{\scriptsize$\pm$0.38} & 48.86 \\
\tightmidrule
\rowcolor{TableMMEarthBody}Magnitude & 29.20\,{\scriptsize$\pm$6.13} & 40.00\,{\scriptsize$\pm$1.55} & 47.67\,{\scriptsize$\pm$1.40} & 47.79\,{\scriptsize$\pm$1.00} & 41.17 \\
\rowcolor{TableMMEarthBody}Activation & 43.41\,{\scriptsize$\pm$0.73} & \second{43.07}\,{\scriptsize$\pm$2.48} & 49.74\,{\scriptsize$\pm$0.42} & \second{50.04}\,{\scriptsize$\pm$0.81} & 46.56 \\
\rowcolor{TableMMEarthBody}Weighted gradient & \second{44.77}\,{\scriptsize$\pm$0.93} & 40.93\,{\scriptsize$\pm$4.15} & 49.97\,{\scriptsize$\pm$0.37} & 49.84\,{\scriptsize$\pm$0.99} & 46.38 \\
\rowcolor{TableMMEarthBody}Taylor & 43.61\,{\scriptsize$\pm$1.76} & 42.85\,{\scriptsize$\pm$1.16} & \second{50.44}\,{\scriptsize$\pm$0.20} & 49.44\,{\scriptsize$\pm$1.08} & \second{46.58} \\
\tightmidrule
\rowcolor{TableMMEarthBody}\textbf{\method{}} & \best{\better{46.99}}\,{\scriptsize$\pm$0.46} & \best{\better{44.47}}\,{\scriptsize$\pm$0.96} & \best{52.05}\,{\scriptsize$\pm$0.66} & \best{52.20}\,{\scriptsize$\pm$0.33} & \best{\better{48.93}} \\
\tightmidrule
\rowcolor{TableFBPHeader}\multicolumn{6}{l}{\textbf{Five Billion Pixels (mIoU, \%)}} \\
\rowcolor{TableFBPBody}Dense (unpruned) & 62.37\,{\scriptsize$\pm$2.71} & 47.76\,{\scriptsize$\pm$0.76} & 55.26\,{\scriptsize$\pm$2.94} & 50.23\,{\scriptsize$\pm$1.68} & 53.91 \\
\tightmidrule
\rowcolor{TableFBPBody}Magnitude & 48.13\,{\scriptsize$\pm$5.70} & 40.78\,{\scriptsize$\pm$1.61} & 39.68\,{\scriptsize$\pm$5.12} & 39.29\,{\scriptsize$\pm$2.67} & 41.97 \\
\rowcolor{TableFBPBody}Activation & \second{58.67}\,{\scriptsize$\pm$1.32} & 42.83\,{\scriptsize$\pm$2.46} & 43.17\,{\scriptsize$\pm$0.04} & 42.85\,{\scriptsize$\pm$2.00} & 46.88 \\
\rowcolor{TableFBPBody}Weighted gradient & \second{58.67}\,{\scriptsize$\pm$1.56} & 44.24\,{\scriptsize$\pm$0.93} & \second{44.88}\,{\scriptsize$\pm$1.15} & 42.05\,{\scriptsize$\pm$2.55} & 47.46 \\
\rowcolor{TableFBPBody}Taylor & 58.20\,{\scriptsize$\pm$1.72} & \second{45.46}\,{\scriptsize$\pm$0.91} & 44.12\,{\scriptsize$\pm$1.94} & \second{43.32}\,{\scriptsize$\pm$1.83} & \second{47.78} \\
\tightmidrule
\rowcolor{TableFBPBody}\textbf{\method{}} & \best{60.73}\,{\scriptsize$\pm$1.68} & \best{47.65}\,{\scriptsize$\pm$0.30} & \best{53.51}\,{\scriptsize$\pm$1.11} & \best{46.74}\,{\scriptsize$\pm$2.59} & \best{52.16} \\
\bottomrule
\end{tabular}
\endgroup
\end{table*}

\begingroup\color{black}
Table~\ref{tab:result-final} reports three-seed results at the 50\% joint pruning target. \method\ has the highest pruned mean in 14 of 16 encoder--task settings and the highest average among pruning methods on each task. All pruned models retain the same numbers of heads and neurons within every block. The two exceptions are OlmoEarth on HLS and DFC2020, where another pruning criterion has a higher mean.
\endgroup

Compared with dense adaptation, \method\ exceeds the mean in eight of sixteen settings while removing approximately half of the encoder parameters. Table~\ref{tab:dense-comparison} reports task averages, run-level win rates, and the reported 95\% intervals for the average difference. HLS and DFC2020 gain 0.65 and 0.83 points, with intervals entirely above zero. MMEarth differs by only 0.07 points and its interval includes zero. Five-Billion-Pixels loses 1.75 points on average, with an interval below zero, while remaining ahead of every competing pruning method on the task average. These findings support task-dependent accuracy gains alongside compression; they do not imply that every compact model outperforms dense adaptation or that small individual differences are significant.

\begin{table}[t]
\centering
\small
\begingroup\color{black}
\caption{Dense comparison over three seeds and four encoders. $\Delta$ and its 95\% interval use metric percentage points and unrounded scores. Win rate counts 12 encoder--seed comparisons per task; the eight-of-sixteen result compares encoder--task means.}
\label{tab:dense-comparison}
\vspace{-0.05in}
\setlength{\tabcolsep}{7pt}
\renewcommand{\arraystretch}{1.05}
\begin{tabular}{lrrrrc}
\toprule
\textbf{Task} & \textbf{Dense} & \textbf{\method} & \textbf{Avg. $\Delta$} & \textbf{Win rate} & \textbf{95\% interval} \\
\tightmidrule
\rowcolor{TableHLSBody}HLS & 88.30 & 88.96 & +0.65 & 58.3\% & [+0.32, +1.01] \\
\rowcolor{TableDFCBody}DFC2020 & 52.19 & 53.02 & +0.83 & 75.0\% & [+0.58, +1.10] \\
\rowcolor{TableMMEarthBody}MMEarth & 48.86 & 48.93 & +0.07 & 33.3\% & [-0.53, +0.70] \\
\rowcolor{TableFBPBody}FBP & 53.91 & 52.16 & -1.75 & 16.7\% & [-2.74, -0.66] \\
\bottomrule
\end{tabular}
\endgroup
\end{table}

\begin{tcolorbox}[
    enhanced,
    frame hidden,
    colback=TableHLS!3,
    borderline west={1.6pt}{0pt}{TableHLS!75!black},
    boxrule=0pt,
    arc=0pt,
    boxsep=0pt,
    left=10pt,right=10pt,top=9pt,bottom=9pt,
    before skip=12pt,after skip=12pt
]
{\color{TableHLS!55!black}\bfseries Why \method\ can improve over dense}\par\smallskip
We further examine the original single-run Clay--HLS checkpoints (dense 90.10 and \method\ 91.80 mIoU) by partitioning the held-out test set according to whether a scene's source tile is represented in the training set. Our analysis shows that \method\ improves over dense adaptation by \textbf{1.07 mIoU points} on scenes from training-observed tiles and by \textbf{3.00 points} on scenes from geographically unseen tiles.
The larger gain on unseen tiles persists when the scenes are further stratified by burned-area fraction. This analysis suggests that \method's improvement is not limited to geographic conditions represented during training, and is particularly pronounced under geographic shift, which provides evidence that \method\ helps to improve the generalizability of the pretrained EO model.

\end{tcolorbox}

\subsection{Efficiency Analysis}
\label{sec:experiments-efficiency}

Table~\ref{tab:efficiency} profiles the full HLS encoder--decoder model on one H100 80GB GPU. Pruning lowers latency and peak memory for every encoder, giving up to $1.72\times$ faster training steps and 33.4\% lower training memory. Full-model gains depend on the fraction of runtime affected by pruning: embeddings, decoder, and other unchanged operations still contribute. Thus, the same structural target gives smaller gains for TerraMind ($1.11\times$ inference and $1.20\times$ training-step speedups) than for larger encoders.

On Clay--HLS, the compact model gives $1.51\times$ training-step and $1.46\times$ inference speedups, with peak training memory falling from 19.49 to 12.99 GiB. The three-seed mean mIoU rises from 89.57 to 91.42. The original single-run checkpoints used for timing score 90.10 and 91.80, respectively.

\begin{table*}[t]
\centering
\small
\caption{
Measured full-model efficiency on HLS Burn Scars using one H100 80GB GPU
with BF16 and batch size 4.
Inference latency measures the full forward pass; training-step latency measures one complete training step rather than the full adaptation run.
Peak memory is allocated GPU memory.
}
\label{tab:efficiency}
\setlength{\tabcolsep}{5pt}
\vspace{-0.1in}
\resizebox{\textwidth}{!}{%
\begin{tabular}{llc ccc ccc}
\toprule
& & & \multicolumn{3}{c}{Inference} & \multicolumn{3}{c}{Training} \\
\cmidrule(lr){4-6}
\cmidrule(lr){7-9}
Model & Variant & Params (M)
& Lat. (ms) & Mem. (GiB) & Speedup
& Step (ms) & Mem. (GiB) & Speedup \\
\midrule
DINOv3 & Dense & 315.65 & 25.67 & 3.07 & -- & 84.35 & 9.89 & -- \\
\rowcolor{black!4}
 & \method\ & 164.58 & 19.82 & 2.23 & \textbf{1.30$\times$} & 63.19 & 6.69 & \textbf{1.33$\times$} \\
\addlinespace
Clay & Dense & 323.97 & 60.01 & 2.93 & -- & 216.12 & 19.49 & -- \\
\rowcolor{black!4}
 & \method\ & 172.92 & 41.09 & 2.09 & \textbf{1.46$\times$} & 143.59 & 12.99 & \textbf{1.51$\times$} \\
\addlinespace
OlmoEarth & Dense & 320.30 & 281.86 & 3.59 & -- & 1020.90 & 51.24 & -- \\
\rowcolor{black!4}
 & \method\ & 169.22 & 163.01 & 2.38 & \textbf{1.73$\times$} & 592.11 & 35.72 & \textbf{1.72$\times$} \\
\addlinespace
TerraMind & Dense & 97.02 & 10.62 & 1.64 & -- & 29.96 & 4.39 & -- \\
\rowcolor{black!4}
 & \method\ & 54.55 & 9.56 & 1.40 & \textbf{1.11$\times$} & 24.97 & 3.33 & \textbf{1.20$\times$} \\
\bottomrule
\end{tabular}}
\vspace{-0.2in}
\end{table*}

\paragraph{End-to-end adaptation time.}
Table~\ref{tab:end-to-end} measures complete 20-epoch HLS adaptation, including repeated importance estimation and calibration. \method\ reduces total time relative to dense training for all four encoders, giving $1.05$--$1.22\times$ speedups after pruning overhead. It takes longer than one-shot weighted gradient but achieves higher mIoU on three of four encoders; on OlmoEarth the one-shot baseline is both faster and more accurate. These measurements distinguish net adaptation savings from the larger compact-model training-step speedups.

\begin{table}[t]
\centering
\small
\begingroup\color{black}
\caption{Complete 20-epoch HLS adaptation time in minutes, including pruning overhead. Parentheses give speedup relative to dense. Accuracy is the corresponding single-run mIoU (\%), rather than the three-seed main-table mean.}
\label{tab:end-to-end}
\vspace{-0.05in}
\setlength{\tabcolsep}{5pt}
\renewcommand{\arraystretch}{1.05}
\begin{tabular}{lccc rrr}
\toprule
 & \multicolumn{3}{c}{\textbf{Time (min; speedup)}} & \multicolumn{3}{c}{\textbf{mIoU}} \\
\cmidrule(lr){2-4}\cmidrule(lr){5-7}
\textbf{Encoder} & \textbf{Dense} & \textbf{One-shot} & \textbf{\method} & \textbf{Dense} & \textbf{One-shot} & \textbf{\method} \\
\tightmidrule
\rowcolor{TableHLSBody}DINOv3 & 2.57 & 2.06 (1.25$\times$) & 2.42 (1.06$\times$) & 86.76 & 84.62 & 86.75 \\
\rowcolor{TableHLSBody}Clay & 3.45 & 2.95 (1.17$\times$) & 3.29 (1.05$\times$) & 90.10 & 91.42 & 91.80 \\
\rowcolor{TableHLSBody}OlmoEarth & 12.80 & 7.66 (1.67$\times$) & 10.53 (1.22$\times$) & 86.95 & 86.93 & 86.62 \\
\rowcolor{TableHLSBody}TerraMind & 3.04 & 2.43 (1.25$\times$) & 2.69 (1.13$\times$) & 90.42 & 89.61 & 91.82 \\
\bottomrule
\end{tabular}
\endgroup
\end{table}

\paragraph{Data-loading cost.}
For OlmoEarth on Five-Billion-Pixels, the encoder with the longest dense adaptation run in that comparison, a profile with prewarmed inputs recorded less than one minute of cumulative batch-fetch waiting during a complete run lasting more than one hour. Input waiting was therefore not the dominant bottleneck in this measured configuration.

\subsection{Ablation \& Parameter Study}

\begin{figure}[t]
    \centering
    \includegraphics[width=1\linewidth]{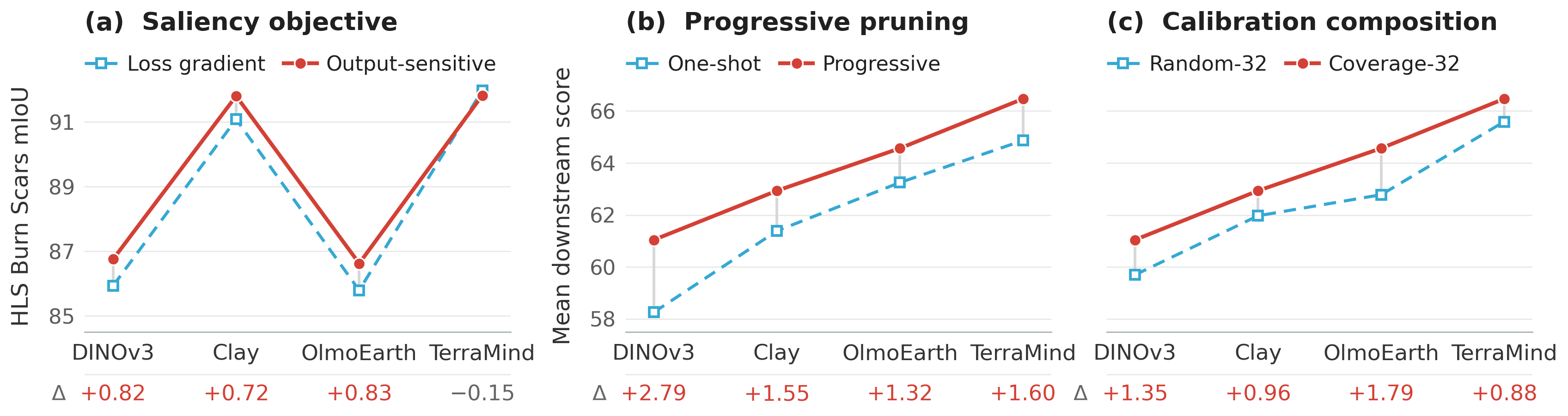}
    \vspace{-0.27in}
    \caption{Ablations of the three components of \method:
(a) output-sensitive saliency,
(b) progressive pruning, and
(c) coverage-based calibration.}
    \label{fig:ablation}
    \vspace{-0.2in}
\end{figure}

Here we provide detailed ablation and parameter study on \method.
Each ablation changes the component or parameter under study while keeping
the remaining experimental conditions fixed within the comparison. Further details are provided in Appendix \ref{app:exp_ablation}.

\paragraph{Existing criteria under the same progressive schedule.}
\label{sec:matched-scoring}
Table~\ref{tab:progressive-criteria} applies all four baseline criteria with \method's ten stages ending at epoch 5, structural budget, and training protocol over three HLS seeds. Progressive pruning improves many one-shot baselines; \method\ has the highest mean on three encoders and ties Taylor on OlmoEarth. This comparison retains the original calibration policies. Appendix~\ref{app:matched-criteria} additionally shares Coverage-32 on HLS and MMEarth to isolate scoring.

\paragraph{Post-hoc comparison.}
The post-hoc reference in Table~\ref{tab:progressive-criteria} is evaluated immediately after direct pruning, without further fine-tuning or recovery. It scores below dense adaptation and \method\ on all four HLS encoders.

\begin{table}[t]
\centering
\small
\begingroup\color{black}
\caption{Additional HLS comparisons (mIoU, mean $\pm$ standard deviation over three seeds). Magnitude, Activation, weighted gradient, Taylor, and \method\ share the progressive schedule; Dense and Post-hoc are separate references; Post-hoc receives no training after pruning. The progressive baselines retain Random-32 and \method\ retains Coverage-32.}
\label{tab:progressive-criteria}
\vspace{-0.05in}
\setlength{\tabcolsep}{7pt}
\renewcommand{\arraystretch}{1.05}
\begin{tabular}{lcccc}
\toprule
\textbf{Method} & \textbf{DINOv3} & \textbf{Clay} & \textbf{OlmoEarth} & \textbf{TerraMind} \\
\tightmidrule
\rowcolor{TableHLSBody}Dense & 86.27\,{\scriptsize$\pm$0.43} & 89.57\,{\scriptsize$\pm$0.65} & 86.53\,{\scriptsize$\pm$0.78} & 90.85\,{\scriptsize$\pm$0.50} \\
\tightmidrule
\rowcolor{TableHLSBody}Post-hoc & 51.24\,{\scriptsize$\pm$2.87} & 83.57\,{\scriptsize$\pm$0.69} & 82.30\,{\scriptsize$\pm$1.02} & 87.90\,{\scriptsize$\pm$1.55} \\
\tightmidrule
\rowcolor{TableHLSBody}Magnitude & 79.23\,{\scriptsize$\pm$0.60} & 90.31\,{\scriptsize$\pm$0.24} & 85.28\,{\scriptsize$\pm$1.50} & 89.72\,{\scriptsize$\pm$0.73} \\
\rowcolor{TableHLSBody}Activation & 85.55\,{\scriptsize$\pm$1.29} & 90.50\,{\scriptsize$\pm$0.30} & 86.12\,{\scriptsize$\pm$0.98} & 90.44\,{\scriptsize$\pm$0.76} \\
\rowcolor{TableHLSBody}Weighted Gradient & 86.09\,{\scriptsize$\pm$0.94} & 90.79\,{\scriptsize$\pm$0.26} & 86.41\,{\scriptsize$\pm$0.23} & 90.09\,{\scriptsize$\pm$0.89} \\
\rowcolor{TableHLSBody}Taylor & 85.20\,{\scriptsize$\pm$0.62} & 90.11\,{\scriptsize$\pm$1.51} & 86.47\,{\scriptsize$\pm$0.29} & 90.99\,{\scriptsize$\pm$0.60} \\
\tightmidrule
\rowcolor{TableHLSBody}\textbf{\method{}} & 86.70\,{\scriptsize$\pm$0.21} & 91.42\,{\scriptsize$\pm$0.40} & 86.47\,{\scriptsize$\pm$0.23} & 91.24\,{\scriptsize$\pm$0.66} \\
\bottomrule
\end{tabular}
\endgroup
\end{table}

\textbf{Effect of the saliency objective.}
To isolate the role of output-sensitive scoring, we replace \method's output response with the supervised task loss while keeping the pruning schedule, calibration data, structural groups, and training protocol unchanged. As shown in Figure~\ref{fig:ablation}(a), output-sensitive \method\ improves over the loss-gradient variant for three of the four encoders, while TerraMind differs by only 0.15 points in the opposite direction. This controlled comparison supports our use of the model's current output response for structural selection rather than weighting saliency by the instantaneous supervised correction signal.

\begin{table}[t]
\centering
\small
    \caption{Pruning ablations on Clay with HLS Burn Scars.
(a) Performance across different sparsity levels.
(b) Validation and test mIoU for different pruning-phase durations. All scores are mIoU (\%).
W.~grad.\ denotes weighted gradient.}
\label{tab:pruning-ablations}
\vspace{-.05in}
\setlength{\tabcolsep}{3.5pt}
\renewcommand{\arraystretch}{1.12}

\begin{minipage}[t]{0.64\linewidth}
\centering
\textbf{(a) Sparsity levels.}\par\vspace{2pt}

\begin{tabular}{@{}crrrr>{\columncolor{DeltaBackground}[\tabcolsep][0pt]}r@{}}
\toprule
Target & Magnitude & Activation & W.~grad. & Taylor & \method \\
\midrule
25\% & 91.01 & 91.43 & \textbf{91.50} & 90.74 & 91.39 \\
50\% & 90.03 & 90.29 & 91.42 & 91.47 & \textbf{91.80} \\
75\% & 89.33 & 89.50 & 89.41 & 88.97 & \textbf{90.49} \\
\bottomrule
\end{tabular}
\end{minipage}%
\hfill
\begin{minipage}[t]{0.33\linewidth}
\centering
\textbf{(b) Pruning-phase duration}\par\vspace{2pt}

\begin{tabular}{@{}crr>{\columncolor{DeltaBackground}[\tabcolsep][0pt]}r@{}}
\toprule
End epoch & Val & Test & $\Delta$ \\
\midrule
2  & 92.89 & 91.24
   & \textcolor{DeltaNegative}{$-0.56$} \\
5  & 92.54 & \textbf{91.80}
   & $0.00$ \\
10 & \textbf{93.15} & 91.65
   & \textcolor{DeltaNegative}{$-0.15$} \\
\bottomrule
\end{tabular}
\end{minipage}
\vspace{-.05in}
\end{table}

\begin{figure}[t]
    \centering
    \includegraphics[width=0.5\linewidth]{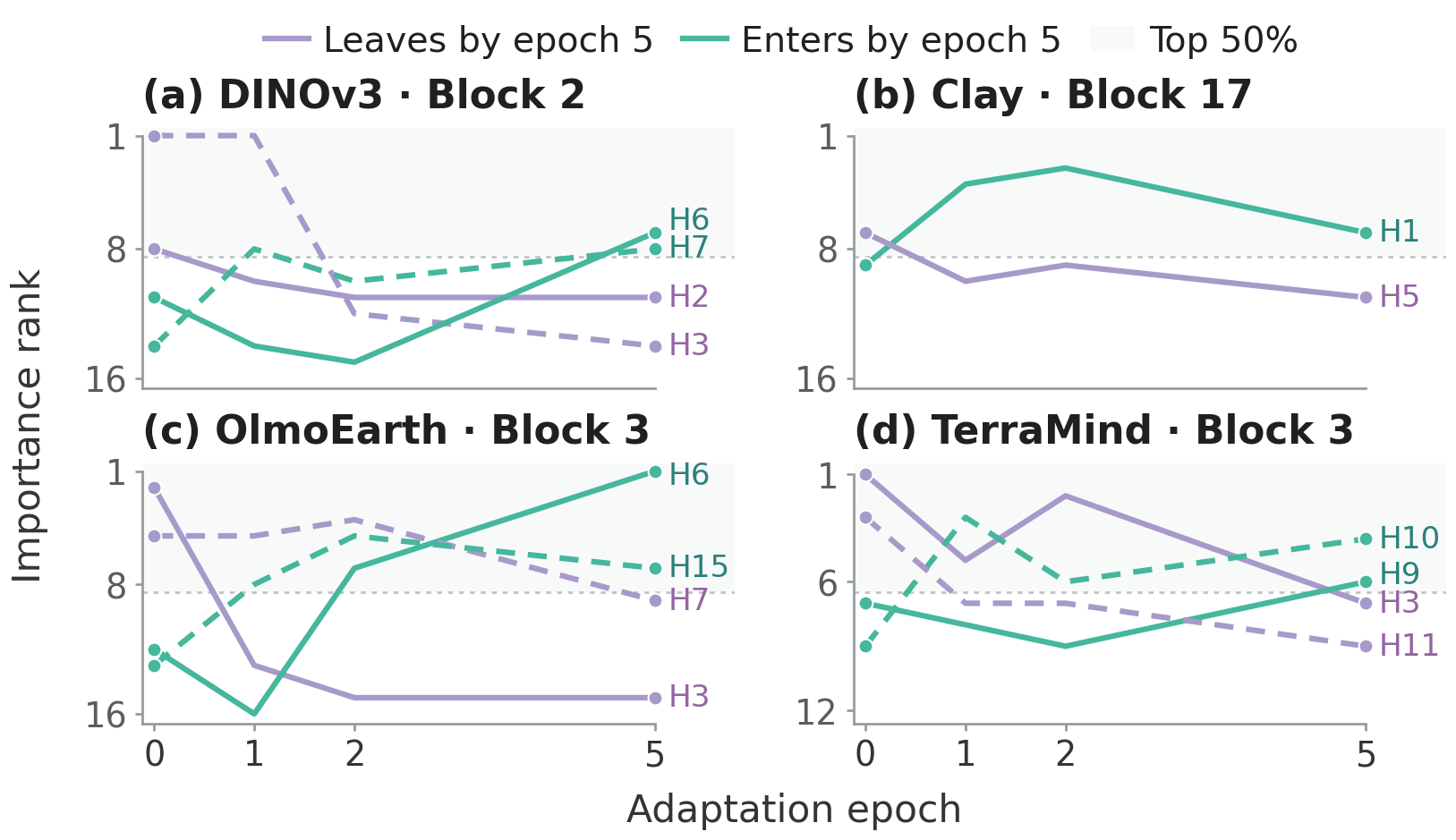}

    \caption{Examples of attention-head importance evolving during task adaptation.
During downstream adaptation, initially high-ranked heads can fall below
the top-50\% selection threshold, while initially excluded heads rise
into the selected set.}
    \label{fig:adaptation}
\end{figure}
\textbf{Effect of progressive pruning.}
With output-sensitive scoring fixed, progressive removal ending at epoch 5 improves over removing all structures before optimization (Figure~\ref{fig:ablation}(b)). Dense HLS adaptation provides complementary evidence: Figure~\ref{fig:adaptation} shows initially high-ranked heads falling below the top-50\% threshold and initially excluded heads entering it. Re-estimation allows pruning decisions to follow these changing rankings, while training between stages provides recovery.

\textbf{Effect of calibration composition.}
Figure~\ref{fig:ablation}(c) compares random and coverage-based calibration subsets, where Coverage-32 consistently improves performance across all settings. The largest gain is on TerraMind--Five-Billion-Pixels, because of this task's high heterogeneity.
These results show that calibration data composition substantially affects pruning quality, supporting our observation that structural importance should be estimated on inputs that represent the range and coverage of downstream task conditions.

\textbf{Sensitivity to the pruning ratio.}
We evaluate Clay--HLS at pruning sparsity levels of 25\%, 50\%, and 75\%, using the same process budget for each method (Table~\ref{tab:pruning-ablations}(a)). At 25\%, all methods exceed the dense reference, and \method\ is competitive with the best baseline. At 50\% and 75\%, it achieves the highest mIoU. The difference is most consequential at 75\%: all four baselines fall below dense, whereas \method\ still reaches better performance compared with the full model (90.10). \method\ therefore retains an accuracy advantage over dense adaptation even at this substantially reduced capacity, extending the main result beyond the 50\% pruning setting.

\textbf{Duration of the pruning phase.}
Finally, we vary the epoch at which Clay--HLS reaches the final pruning target to examine the trade-off between gradual compression towards the final compact model. Table~\ref{tab:pruning-ablations}(b) reports the results when pruning ends at epoch 2, 5, and 10, respectively. All three schedules exceed the dense reference. The epoch-10 schedule achieves the highest validation score, while epoch 5 achieves the highest test score, so extending the pruning phase does not consistently improve performance across the two splits.

\section{Related Work}

\textbf{Earth observation foundation models.}
Earth observation foundation models (EOFMs) learn transferable representations from satellite imagery through
contrastive learning \citep{stojnic2021cleofm,manas2021seco,ayush2021cleofm} and
masked autoencoders \citep{he2022mae,cong2022satmae,reed2023scalemae,jakubik2023prithvi}.
Diffusion- \citep{khanna2024diffusionsat} and JEPA-based \citep{li2024sarjepa,astruc2025anysat} approaches have also been studied.
Recent EOFMs have emphasized heterogeneous observations:
Clay \citep{clay2025model} and DOFA \citep{xiong2025dofa} utilize wavelength-aware dynamic components to generate patch embeddings,
 while RingMoE \citep{bi2025ringmoe}, OlmoEarth \citep{herzog2025olmoearth} and TerraMind \citep{jakubik2025terramind} learn representations across modalities.
General-purpose ViTs have also shown strong performance when generalizing to EO tasks. DINOv3 introduces Gram anchoring to improve dense feature maps and achieves competitive performance with EOFMs \citep{simeoni2025dinov3}.

\textbf{Model pruning and compression.}
Pruning reduces the computational cost of neural networks by removing weights or structures \citep{lecun1989optimal}. Unstructured pruning methods remove individual weights based on a saliency score but result in irregular sparsity patterns that require specialized software or hardware for speedups \citep{cheng2024surveypruning}.
Pruning methods discard weights based on magnitude \citep{han2015deep}, weight-activation norm products \citep{sun2024wanda}, or weight-gradient products (e.g., SNIP \citep{lee2019snip}, SynFlow \citep{tanaka2020synflow}).
Structured pruning, on the other hand, reduces the size of neural networks by removing entire channels, attention heads, MLP neurons, or layers, achieving practical speedups without special software or hardware \citep{cheng2024surveypruning}. \citet{molchanov2017pruning} prunes CNNs using a first-order Taylor expansion,
\citet{xia2022cofi} uses learnable masks and a layerwise distillation objective,
while \citet{zhu2021pruning} learns sparse importance scores to prune the linear projection dimensions in ViTs.
\citet{yu2022wdpruning} prunes heads and dimensions via learnable saliency and drops blocks using plug-in  classifiers, NViT applies a Hessian-based criterion \citep{yang2023hessian}, and Isomorphic Pruning identifies and ranks isomorphic substructures using graph representations \citep{fang2024isomorphicpruning}.
In mixture-of-experts Transformers, ResMoE \citep{ai2025resmoe} computes a shared expert as a Wasserstein barycenter and compresses each expert's residual weights.

\textbf{Efficient EOFMs.}
Several efforts have been made toward developing efficient EOFMs. \citet{du2025onorbit}
applies knowledge distillation to Prithvi-EO-2.0 for on-orbit satellite deployment.
Other methods focus on the fine-tuning stage: \citet{escofet2026pefteo} evaluates LoRA, visual prompt tuning, and ViT adapters on several EOFMs, and \citet{snyder2026dlrt} uses dynamical low-rank training during transfer learning to compress ViT-based geospatial models.
Recent works have also explored pruning for EOFMs. SIMPLER \citep{barreiro2026simpler} uses Centered Kernel Alignment to measure layer-wise representation similarity and truncates redundant layers, while \citet{said2026geopruning} compares structured magnitude-, Taylor-, and Hessian-based pruning methods on fully fine-tuned model checkpoints.
\citet{hackel2026slimmability} studies representational redundancy through uniform width reduction of pretrained EOFMs. Their post-hoc setting keeps encoder weights frozen, truncates FFN hidden dimensions and dimensions within every attention head, and evaluates KNN classifiers or lightweight task heads. Their separate learned-slimmability experiments concern pretraining with width sampling. \method\ instead selects complete attention heads and MLP neurons during supervised downstream adaptation, repeatedly updating task-dependent scores while the encoder and decoder learn together. Their post-hoc analysis establishes substantial compressibility; our focus is how to select retained structures during adaptation and measure the resulting training and deployment costs.

\section{Conclusion}

We present \method, a framework for structured pruning during the early stages of EOFM adaptation. It combines output-sensitive scoring with progressive removal and calibration data coverage. Across four encoders and four tasks, \method\ removes approximately half of the encoder parameters while achieving the highest mean among the compared pruning methods in 14 of 16 settings and exceeding the dense mean in eight over three seeds. Accuracy gains depend on the task: the averages improve on HLS and DFC2020, are close on MMEarth, and decrease on Five-Billion-Pixels. Full-model profiling confirms reductions in training-step latency, inference latency, and memory consumption, and a complete training profile demonstrates a net reduction in adaptation time.
These findings show that substantial compression can accompany
improved downstream accuracy, supporting an approach to adaptation
that learns both how to update pretrained parameters and which
structures the downstream model should retain.

\clearpage

\section*{AI Use Statement}

In this work, we have used LLMs to help refine the paper writing and check grammar errors. We have reviewed all AI-assisted work. We take responsibility for the final content of this work, including text produced with the aid of generative AI.

\section*{Ethics Statement}
As a model compression method, \method\ primarily targets reducing the resource demands of Earth foundation models without altering their behavior or capabilities.
We do not foresee direct societal risks or misuse arising uniquely from this work.
However, as with any efficiency technique, care should be taken to ensure that improved accessibility to large models does not inadvertently facilitate harmful or unintended applications.

\clearpage
\bibliography{references}
\bibliographystyle{iclr2027_conference}

\clearpage
\appendix

\section{Additional experimental details}
\label{app:exp_setting}

\subsection{Foundation models and shared decoder}

We use the released checkpoints of DINOv3 ViT-L SAT-493M
\citep{simeoni2025dinov3}, Clay v1.5 \citep{clay2025model}, OlmoEarth v1-Large
\citep{herzog2025olmoearth}, and TerraMind 1.0 Base
\citep{jakubik2025terramind}. Table~\ref{tab:models} reports the structures
discovered by our pruning implementation. Parameter counts include the encoder
and its input adapter but exclude the downstream decoder. DINOv3 uses RGB;
the other encoders use their released multispectral input adapters and the
available task bands.

\begin{table}[htbp]
\centering
\small
\caption{{Released encoders used in the controlled
study. ``Heads'' reports the number of heads times the per-head width.}}
\setlength{\tabcolsep}{4pt}
\resizebox{\textwidth}{!}{%
\begin{tabular}{lcccccccl}
\toprule
Encoder & Input & Patch & Blocks & Width & MLP width & Heads & Params & Checkpoint license \\
\midrule
DINOv3 ViT-L (SAT-493M) & RGB & 16 & 24 & 1024 & 4096 & $16{\times}64$ & 303.1M & DINOv3 License \\
Clay v1.5 & Multispectral & 8 & 24 & 1024 & 4096 & $16{\times}64$ & 311.4M & OpenRAIL-M \\
OlmoEarth v1-Large & Multispectral & 8 & 24 & 1024 & 4096 & $16{\times}64$ & 307.8M & OlmoEarth Artifact License \\
TerraMind 1.0 Base & Multispectral & 16 & 12 & 768 & 2048 & $12{\times}64$ & 86.1M & Apache-2.0 \\
\bottomrule
\end{tabular}%
}
\label{tab:models}
\end{table}

Every encoder is paired with the same newly initialized UPerNet-style decoder
\citep{xiao2018upernet}. A projection of the final ViT feature map is converted
into a four-level feature pyramid at strides 4, 8, 16, and 32. The decoder uses
256 channels, pyramid-pooling bins $\{1,2,3,6\}$, GroupNorm, GELU, and dropout
0.1, followed by bilinear resizing to the target resolution. We optimize every
encoder and decoder parameter; no linear probing or frozen-encoder setting is
used. For each encoder--task pair, the decoder architecture, width, and random-initialization protocol are held fixed across methods. A larger unpruned decoder can reduce the full-model speedup from encoder compression. NewOrder requires a differentiable task response rather than a particular decoder: a linear classifier, patch projection, or lightweight convolutional head can also provide it. In a prospective linear-probing setting, encoder weights could remain frozen for optimization while gradients are enabled for sensitivity estimation. Multi-label prediction could use a scalar aggregation of class logits, with calibration coverage extended to rare labels. These extensions are compatible with the procedure but are not evaluated here.

\subsection{Tasks, splits, and preprocessing}

Table~\ref{tab:datasets} gives the exact splits consumed by the training
pipeline. HLS Burn Scars \citep{phillips2023hls} contains six-band Harmonized
Landsat--Sentinel imagery for binary burn-scar mapping. We deterministically
split its 540 released training scenes into 486 training and 54 validation
scenes and use the 264 scenes in the released validation
directory only as the held-out test set. DFC2020 \citep{robinson2021dfc} uses
13-band Sentinel-2 imagery; its labels are mapped to eight land-cover classes,
with invalid pixels ignored. Five-Billion-Pixels \citep{TONG2023178} uses
four-band Gaofen-2 imagery for 24-class land-cover mapping; unlabeled pixels are
ignored. MMEarth  \citep{gordon2026mmearthbenchglobalmodeladaptation} is a dense above-ground
biomass regression task. We select checkpoints on its validation split and
report only the geographically disjoint test split in the main table.

\begin{table}[htbp]
\centering
\small
\setlength{\tabcolsep}{5pt}
\caption{{Downstream task inputs and split sizes.
``Source input'' describes the stored task sample before model-specific band
selection.}}
\begin{tabular}{lcccccl}
\toprule
Task & Source input & Targets & Train & Validation & Test & Metric \\
\midrule
HLS Burn Scars & $6{\times}512{\times}512$ & 2 classes & 486 & 54 & 264 & mIoU \\
DFC2020 & $13{\times}128{\times}128$ & 8 classes & 41,535 & 4,617 & 8,874 & mIoU \\
MMEarth biomass & $12{\times}128{\times}128$ & Regression & 10,665 & 2,286 & 3,156 (geo.) & Pixel $R^2$ \\
Five-Billion-Pixels & $4{\times}256{\times}256$ & 24 classes & 19,651 & 2,183 & 5,459 & mIoU \\
\bottomrule
\end{tabular}
\label{tab:datasets}
\end{table}

Inputs are converted to reflectance and normalized with each checkpoint's
released preprocessing statistics. DINOv3 receives the task's RGB bands.
Clay, OlmoEarth, and TerraMind receive the compatible multispectral bands from
their pretrained input adapters; atmospheric Sentinel-2 bands unsupported by
an adapter are omitted. For Five-Billion-Pixels, each band is first clipped to
its training-set mean plus or minus two standard deviations and scaled to
$[0,1]$, before model-specific normalization. Segmentation training uses random
crops where required, horizontal and vertical flips, and rotations by multiples
of 90 degrees; evaluation uses deterministic center crops. We do not augment
MMEarth biomass samples.

\subsection{Optimization and model selection}

The main experiments use 20 training epochs, distributed data parallelism on
four NVIDIA H100 80GB GPUs, and BF16 autocast. We optimize with AdamW, weight
decay 0.01, cosine learning-rate decay, linear warmup over the first 10\% of
optimizer steps, and gradient clipping at norm 1.0. The encoder learning rate
is one tenth of the decoder learning rate. Segmentation uses cross-entropy over
valid pixels; biomass regression uses Huber loss with $\delta=10$.

For HLS, DFC2020, and MMEarth, each dense or pruned setting receives the same
20-configuration search budget. Decoder learning rates
$\{3{\times}10^{-5},10^{-4},3{\times}10^{-4},10^{-3},3{\times}10^{-3}\}$
are crossed with global batch sizes $\{8,16,32,64\}$ for HLS,
$\{32,64,128,256\}$ for DFC2020, and $\{16,32,64,128\}$ for MMEarth.
Five-Billion-Pixels uses fixed decoder and encoder learning rates of
$3{\times}10^{-4}$ and $3{\times}10^{-5}$, respectively, with global batch 64
and a per-GPU microbatch of 4. Compatible per-GPU microbatches and gradient
accumulation realize the requested global batch sizes.

Checkpoints and hyperparameters are selected by validation mIoU or $R^2$, and the selected checkpoint is evaluated on the held-out test set.

\subsection{Pruning criteria and calibration}
\label{app:calibration}

All pruning methods operate on the dependency-coupled attention-head and
MLP-neuron groups described in Appendix~\ref{app:structural-groups} and use the
same physical deletion rules. Magnitude sums absolute parameter values within
each group \citep{han2015deep}. Activation weights parameter magnitudes
by the $\ell_2$ norms of their input activations \citep{sun2024wanda}.
Weighted gradient sums the magnitudes of the parameter--gradient products for
the supervised task loss \citep{lee2019snip}. Group Taylor takes the absolute
value after summing the signed first-order terms within each group
\citep{molchanov2017pruning}. \method\ uses the output response in
Equation~\ref{eq:output-response} and aggregates its parameter sensitivities
according to Equation~\ref{eq:\method-group-score}.

Data-dependent scoring uses 32 training examples, calibration batch size 1,
and sampling seed 42. The main-table data-dependent baselines use Random-32; \method\ uses Coverage-32. Appendix~\ref{app:matched-criteria} reports the additional comparisons sharing Coverage-32 and a progressive schedule. Magnitude requires no calibration data, and dense
adaptation performs no structural scoring. Activation uses input
activations; weighted gradient and Taylor also use training targets. \method\ computes its score from the encoder--decoder output without a supervised loss.

\paragraph{Terrain coverage.}
For \method, we sample the calibration images at random subject to coverage of the
terrain groups represented in the training set. Let $\mathcal T(x)$ denote the
terrain groups associated with an image and $\mathcal T_{\mathrm{tr}}$ the set
of groups in the training data. The calibration subset satisfies
\begin{equation}
    |\mathcal C|=32,
    \qquad \bigcup_{x\in\mathcal C}\mathcal T(x)=\mathcal T_{\mathrm{tr}}.
    \label{eq:app-calibration-coverage}
\end{equation}
This rule applies to all four downstream tasks, including biomass regression.
It uses terrain-group coverage to represent geographic heterogeneity within a
fixed scoring budget. Table~\ref{tab:\method-calibration-coverage-seed42} compares
this Coverage-32 composition with Random-32, which samples the same number of
training examples without the coverage constraint. Calibration examples are
selected from the training split.

\subsection{Pruning schedule and structural budget}
\label{app:pruning-schedule}

In the main comparison, each method removes 50\% of the attention heads and
50\% of the MLP neurons in every Transformer block, subject to integer counts
and retaining at least one structure of each type. This target specifies the
removable internal widths. Embeddings, the block output widths, and the
decoder remain intact, so the percentage reduction in encoder parameters is
approximately, rather than exactly, 50\%.

Magnitude, Activation, weighted gradient, and Taylor compute their
rankings once before optimization and train the resulting compact model for
20 epochs. \method\ interleaves ten pruning stages with joint encoder--decoder
training during the first five epochs. The cumulative targets are
$\{5,10,\ldots,50\}\%$, with stage boundaries spaced uniformly in optimizer
steps. At each stage, importance is recomputed on the current model, and the
lowest-scoring surviving heads and neurons are removed separately within each
block. Epochs 6--20 train the final compact architecture. The pruning phase is
part of the same 20-epoch adaptation budget. All methods begin with released
pretrained encoders and newly initialized decoders.

\subsection{Further Details on Ablation \& Parameter Study}
\label{app:exp_ablation}

The main text examines the components of \method\ through controlled
ablations and parameter studies. Here, we provide the detailed numerical
results for the saliency, progressive pruning, and calibration ablations
summarized in the main-text figures. We additionally compare local and
global structural allocation to examine the choice of pruning budget
across Transformer blocks.

\paragraph{Local versus global allocation.}
\method\ adopts a local-style pruning where each attention and MLP layer applies the same sparsity. We compare this local-style with a global-style pruning where structured across all layers are ranked together in Table ~\ref{tab:\method-controlled-hls}(a).
At the same pruning target, local allocation achieves higher performance than global allocation for all four models, supporting \method's per-block local allocation in this setting.

\begin{table}[t]
\centering
\small
\caption{
Controlled \method\ ablations on HLS Burn Scars.
(a) Local versus global structural allocation.
(b) Supervised loss-gradient versus output-sensitive saliency.
Bold marks the better value in each pair; $\Delta$ is relative to the first variant.
}
\label{tab:\method-controlled-hls}
\setlength{\tabcolsep}{5.5pt}
\renewcommand{\arraystretch}{1.12}

\begin{minipage}[t]{0.48\linewidth}
\centering
\textbf{(a) Structural allocation}\vspace{2pt}

\begin{tabular}{@{}lrr>{\columncolor{DeltaBackground}[\tabcolsep][0pt]}r@{}}
\toprule
Model & Global & Local & $\Delta$ \\
\midrule
DINOv3    & 84.86 & \textbf{86.75} & \textcolor{DeltaPositive}{+1.89} \\
Clay      & 91.60 & \textbf{91.80} & \textcolor{DeltaPositive}{+0.20} \\
OlmoEarth & 86.60 & \textbf{86.62} & \textcolor{DeltaPositive}{+0.02} \\
TerraMind & 90.38 & \textbf{91.82} & \textcolor{DeltaPositive}{+1.44} \\
\bottomrule
\end{tabular}
\end{minipage}
\hfill
\begin{minipage}[t]{0.48\linewidth}
\centering
\textbf{(b) Saliency objective}\vspace{2pt}

\begin{tabular}{@{}lrr>{\columncolor{DeltaBackground}[\tabcolsep][0pt]}r@{}}
\toprule
Model & Loss grad. & \method\ & $\Delta$ \\
\midrule
DINOv3    & 85.93 & \textbf{86.75} & \textcolor{DeltaPositive}{+0.83} \\
Clay      & 91.08 & \textbf{91.80} & \textcolor{DeltaPositive}{+0.72} \\
OlmoEarth & 85.79 & \textbf{86.62} & \textcolor{DeltaPositive}{+0.83} \\
TerraMind & \textbf{91.97} & 91.82 & \textcolor{DeltaNegative}{-0.15} \\
\bottomrule
\end{tabular}
\end{minipage}
\end{table}

\begin{table*}[t]
\centering\small
\caption{Calibration composition for \method.}
\label{tab:\method-calibration-coverage-seed42}
\setlength{\tabcolsep}{7pt}\renewcommand{\arraystretch}{1.12}
\begin{tabular}{@{}llrr>{\columncolor{DeltaBackground}[\tabcolsep][0pt]}r@{}}\toprule
Task & Model & Random-32 & Coverage-32 & $\Delta$ \\\midrule
HLS & DINOv3 & 85.03 & \textbf{86.75} & \textcolor{DeltaPositive}{+1.72} \\
 & Clay & 91.52 & \textbf{91.80} & \textcolor{DeltaPositive}{+0.28} \\
 & OlmoEarth & 83.94 & \textbf{86.62} & \textcolor{DeltaPositive}{+2.68} \\
 & TerraMind & 91.03 & \textbf{91.82} & \textcolor{DeltaPositive}{+0.79} \\
\midrule
DFC2020 & DINOv3 & 49.13 & \textbf{49.80} & \textcolor{DeltaPositive}{+0.67} \\
 & Clay & 49.69 & \textbf{52.30} & \textcolor{DeltaPositive}{+2.61} \\
 & OlmoEarth & 53.30 & \textbf{54.77} & \textcolor{DeltaPositive}{+1.47} \\
 & TerraMind & 53.92 & \textbf{54.70} & \textcolor{DeltaPositive}{+0.78} \\
\midrule
MMEarth & DINOv3 & 44.93 & \textbf{46.58} & \textcolor{DeltaPositive}{+1.65} \\
 & Clay & \textbf{44.70} & \textbf{44.70} & \textcolor{black}{+0.00} \\
 & OlmoEarth & 51.10 & \textbf{52.31} & \textcolor{DeltaPositive}{+1.22} \\
 & TerraMind & 51.82 & \textbf{52.89} & \textcolor{DeltaPositive}{+1.07} \\
\midrule
FBP & DINOv3 & 59.37 & \textbf{61.35} & \textcolor{DeltaPositive}{+1.98} \\
 & Clay & 47.01 & \textbf{47.72} & \textcolor{DeltaPositive}{+0.72} \\
 & OlmoEarth & 51.27 & \textbf{53.42} & \textcolor{DeltaPositive}{+2.15} \\
 & TerraMind & 42.81 & \textbf{48.27} & \textcolor{DeltaPositive}{+5.46} \\
\bottomrule\end{tabular}
\end{table*}

\begin{table*}[t]
\centering\small
\caption{\method\ with one-shot versus dynamic progressive pruning. Progressive
uses ten stages ending at epoch 5. Bold marks the larger value in each pair.}
\label{tab:\method-progressive-oneshot-seed42}
\setlength{\tabcolsep}{7pt}\renewcommand{\arraystretch}{1.12}
\begin{tabular}{@{}llrr>{\columncolor{DeltaBackground}[\tabcolsep][0pt]}r@{}}\toprule
Task & Model & One-shot & Progressive & $\Delta$ \\\midrule
HLS & DINOv3 & 83.51 & \textbf{86.75} & \textcolor{DeltaPositive}{+3.24} \\
 & Clay & 91.44 & \textbf{91.80} & \textcolor{DeltaPositive}{+0.36} \\
 & OlmoEarth & 85.90 & \textbf{86.62} & \textcolor{DeltaPositive}{+0.72} \\
 & TerraMind & 91.01 & \textbf{91.82} & \textcolor{DeltaPositive}{+0.81} \\
\midrule
DFC2020 & DINOv3 & 47.27 & \textbf{49.80} & \textcolor{DeltaPositive}{+2.53} \\
 & Clay & 50.34 & \textbf{52.30} & \textcolor{DeltaPositive}{+1.96} \\
 & OlmoEarth & {53.54} & \textbf{54.77} & \textcolor{DeltaPositive}{+1.23} \\
 & TerraMind & 52.80 & \textbf{54.70} & \textcolor{DeltaPositive}{+1.90} \\
\midrule
MMEarth & DINOv3 & 43.99 & \textbf{46.58} & \textcolor{DeltaPositive}{+2.59} \\
 & Clay & 42.38 & \textbf{44.70} & \textcolor{DeltaPositive}{+2.32} \\
 & OlmoEarth & 50.31 & \textbf{52.31} & \textcolor{DeltaPositive}{+2.00} \\
 & TerraMind & 50.79 & \textbf{52.89} & \textcolor{DeltaPositive}{+2.10} \\
\bottomrule\end{tabular}
\end{table*}

\subsection{Matched scoring comparisons}
\label{app:matched-criteria}

To isolate the scoring criterion, we hold the progressive pruning schedule, Coverage-32 calibration images, structural budget, and training protocol fixed across criteria. Magnitude is data-independent but follows the same pruning schedule. Table~\ref{tab:matched-criteria} gives the additional single-run comparisons on HLS segmentation and MMEarth regression. \method\ has the highest score on three of four HLS encoders and the highest task average; Activation is higher on OlmoEarth. On MMEarth, \method\ has the highest score on every encoder and an average of 49.12, versus 48.14 for the strongest alternative. These comparisons measure the additional benefit of the output-sensitive objective after sharing the schedule and calibration protocol, and complement the complete framework evaluation over four tasks.

\begin{table}[H]
\centering
\small
\begingroup\color{black}
\caption{Scoring criteria under the same progressive schedule and Coverage-32 inputs. Scores are single-run results; bold marks the highest value within each task and column.}
\label{tab:matched-criteria}
\vspace{-0.05in}
\setlength{\tabcolsep}{7pt}
\renewcommand{\arraystretch}{1.05}
\begin{tabular}{lccccc}
\toprule
\textbf{Method} & \textbf{DINOv3} & \textbf{Clay} & \textbf{OlmoEarth} & \textbf{TerraMind} & \textbf{Avg.} \\
\tightmidrule
\rowcolor{TableHLSHeader}\multicolumn{6}{l}{\textbf{HLS Burn Scars (mIoU, \%)}} \\
\rowcolor{TableHLSBody}Magnitude & 79.21 & 90.31 & 86.22 & 90.49 & 86.56 \\
\rowcolor{TableHLSBody}Activation & 85.05 & 90.74 & \best{87.05} & 91.31 & 88.54 \\
\rowcolor{TableHLSBody}Weighted Gradient & 85.60 & 91.09 & 84.72 & 91.11 & 88.13 \\
\rowcolor{TableHLSBody}Taylor & 86.20 & 91.22 & 86.85 & 91.06 & 88.83 \\
\rowcolor{TableHLSBody}\textbf{\method{}} & \best{86.75} & \best{91.80} & 86.62 & \best{91.82} & \best{89.25} \\
\tightmidrule
\rowcolor{TableMMEarthHeader}\multicolumn{6}{l}{\textbf{MMEarth ($R^2$, \%)}} \\
\rowcolor{TableMMEarthBody}Magnitude & 33.49 & 43.02 & 49.48 & 49.21 & 43.80 \\
\rowcolor{TableMMEarthBody}Activation & 43.84 & 43.10 & 52.16 & 50.89 & 47.50 \\
\rowcolor{TableMMEarthBody}Weighted Gradient & 45.31 & 44.68 & 51.42 & 51.15 & 48.14 \\
\rowcolor{TableMMEarthBody}Taylor & 43.63 & 43.30 & 51.76 & 51.38 & 47.52 \\
\rowcolor{TableMMEarthBody}\textbf{\method{}} & \best{46.58} & \best{44.70} & \best{52.31} & \best{52.89} & \best{49.12} \\
\bottomrule
\end{tabular}
\endgroup
\end{table}

\section{Structural groups and physical deletion}
\label{app:structural-groups}

Linear weights are stored with output channels as rows and input channels as
columns. Each group $g$ in Equation~\ref{eq:\method-group-score} contains the
parameter coordinates removed together for one neuron or attention head.
Groups are formed within each encoder block; decoder parameters are excluded.

\paragraph{MLP neurons.}
For neuron $j$, we remove row $j$ of the input projection, its bias entry when
present, and column $j$ of the down projection. A gated MLP requires the same
row and bias entry to be removed from both the gate and value branches.
The down-projection bias is retained because its output dimension is unchanged.

\paragraph{Attention heads.}
For each removed head, we delete the rows and bias entries corresponding to
its channels in the query, key, and value projections, together with the
matching columns of the attention output projection. In a fused QKV matrix,
these rows are taken from each of the three output segments. Each retained
head keeps its original dimension and attention scaling. The attention
output-projection bias is retained.

\paragraph{Physical deletion and interface.}
Retained indices are sorted to preserve channel order. Slicing the coupled
rows, columns, and bias entries reduces the internal projection sizes while
preserving the residual-stream width and the encoder outputs used by the
decoder. The resulting projections execute as dense operators. These grouping
rules cover the attention and MLP structures evaluated in the four encoders;
additional operations that couple intermediate channels require their own
dependency handling.

For the local response analysis, we represent deletion by zeroing the group's
parameter coordinates in the unsliced model. Physical slicing has the same
forward effect under the stated dependency rules when no normalization or
other operation couples removed and retained intermediate channels.

\clearpage

\section{Qualitative Case Study}

\begin{figure}
    \centering
    \includegraphics[width=1\linewidth]{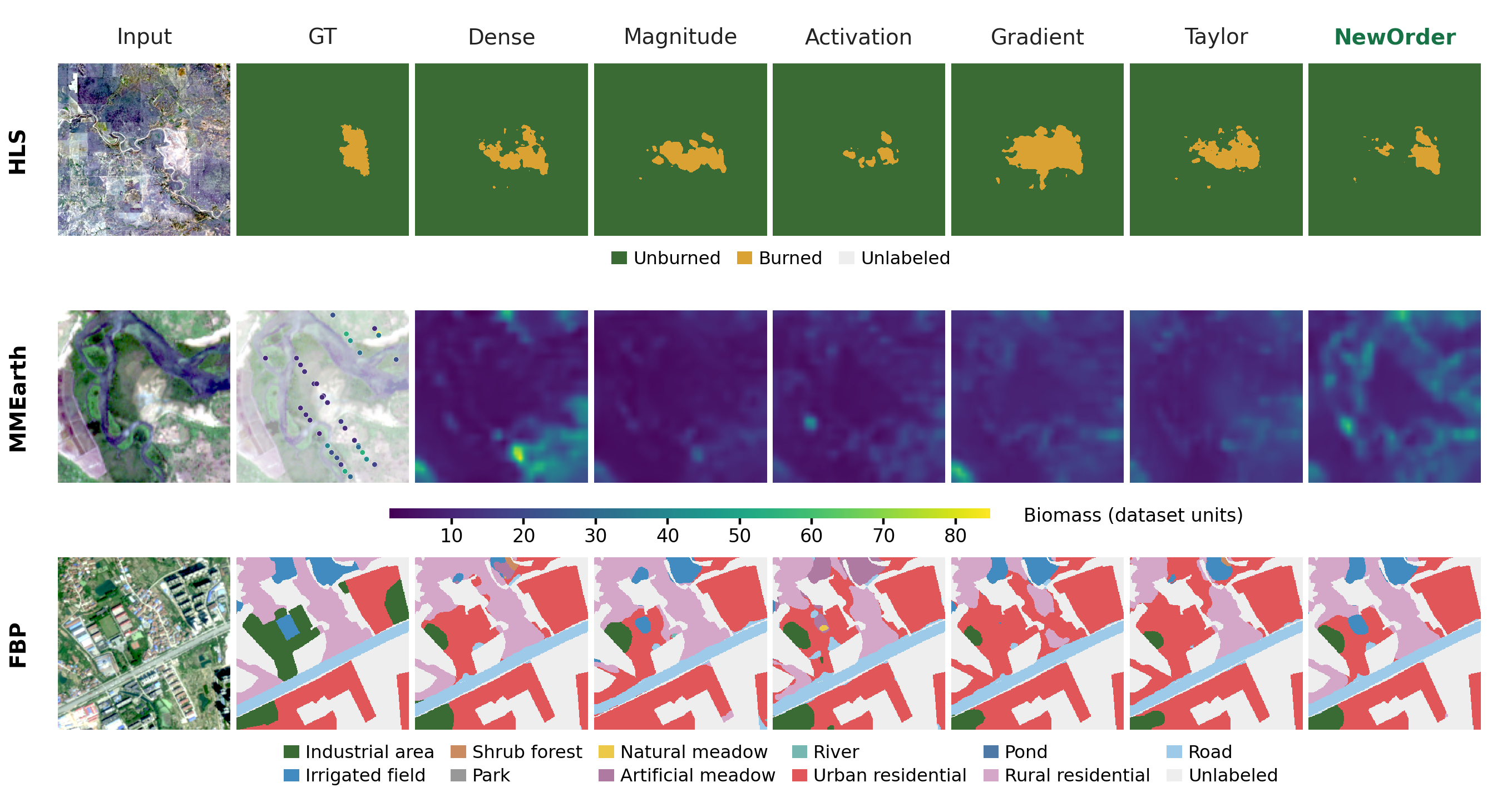}
    \caption{
    Representative qualitative predictions.
    We compare the dense reference and the 50\%-pruned \method{} model against the ground truth.
    }
    \label{fig:case_study}
\end{figure}

In addition to the quantitative comparisons in Table~\ref{tab:result-final}, we visualize representative held-out predictions in Figure~\ref{fig:case_study}. Despite removing approximately half of the encoder parameters, \method{} preserves the main spatial structures and prediction patterns of the dense model while remaining closely aligned with the ground truth. Across the displayed examples, the compact model produces qualitatively comparable predictions without an apparent loss of spatial detail. These cases complement the quantitative results and illustrate that the efficiency gains of \method{} translate to meaningful dense predictions after structured compression.

\clearpage

\section{Structural Saliency Analysis}
\label{app:neworder-structural-analysis}

\subsection{Do different scores preserve the same structures?}
\label{app:neworder-method-agreement}
\paragraph{Output sensitivity versus supervised loss.}
For comparison with Equation~\ref{eq:\method-group-score}, weighted gradient uses
\begin{equation}
 S_{\mathrm{loss}}(g)=\frac{1}{|\mathcal C|}\sum_{(x,y)\in\mathcal C}\sum_{j\in g}
 \left|\theta_j\frac{\partial\mathcal L(f(x;\theta),y)}{\partial\theta_j}\right|.
 \label{eq:loss-group-score}
\end{equation}
This loss derivative weights output sensitivity by the current prediction error. The output-sensitive objective removes that additional error weighting while remaining task-dependent through the inputs and decoder.

\begin{figure}[H]
\centering
\includegraphics[width=.92\linewidth]{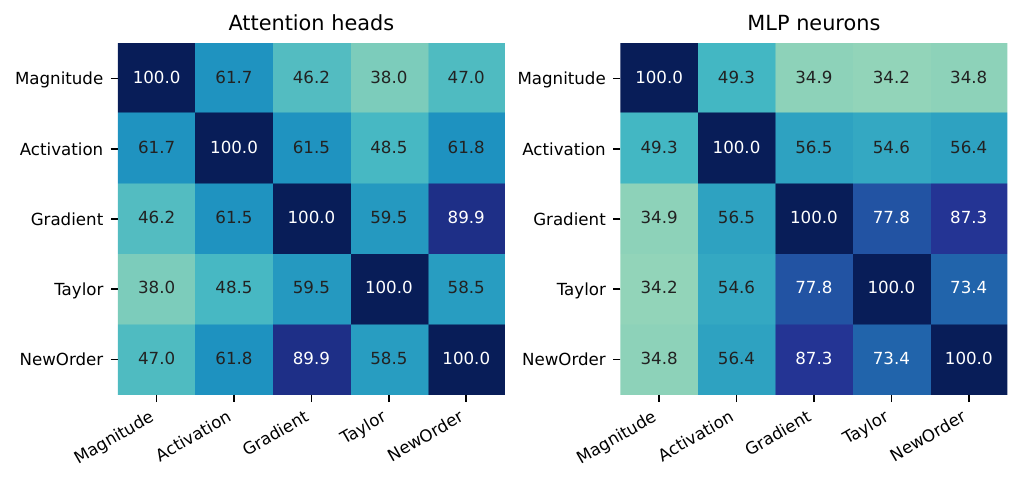}
\caption{Mean retained-set Jaccard (\%) for static saliency criteria.}
\label{fig:neworder-method-agreement}
\end{figure}

\paragraph{Protocol.}
We analyze five saliency criteria on four released pretrained encoders
(DINOv3, Clay, OlmoEarth, and TerraMind) and four downstream tasks
(HLS Burn Scars, DFC2020, MMEarth biomass, and Five-Billion-Pixels).
\paragraph{Measurement.}
For two criteria with retained structure sets $K_a$ and $K_b$, we report
$J(K_a,K_b)=|K_a\cap K_b|/|K_a\cup K_b|$.
An identity comprises the block, structure family, and original unit index.
Figure~\ref{fig:neworder-method-agreement} averages the 16 model--task contexts, separately for heads and neurons.
Repeated copies of the full-mask statistic attached to different top-$k$
diagnostics are counted only once.

\begin{table}[H]
\centering\small
\caption{Mean retained-set Jaccard (\%) against the static \method{} score.}
\label{tab:neworder-static-agreement}
\setlength{\tabcolsep}{8pt}
\renewcommand{\arraystretch}{1.12}
\begin{tabular}{@{}lrr@{}}\toprule
Comparator & Attention & MLP \\ \midrule
Magnitude & 46.98 & 34.80 \\
Activation & 61.76 & 56.40 \\
Gradient & 89.93 & 87.29 \\
Taylor & 58.53 & 73.42 \\
\bottomrule\end{tabular}
\end{table}

\begingroup\color{black}
\paragraph{Result and interpretation.}
The closest agreement is between \method{} and weighted gradient:
89.93\% for heads and 87.29\% for neurons. Agreement with magnitude is much
lower, at 46.98\% and 34.80\%, respectively. Taylor agrees more closely with
\method{} on neurons (73.42\%) than on heads (58.53\%). These observations
show substantial shared preferences between gradient-based scores, together
with nonidentical retained sets. They are consistent with \method{} and
weighted gradient sharing an absolute weight--gradient form while using
different differentiation objectives. Jaccard counts each retained identity equally and does not weight its influence on the task response. Substantial overlap is therefore plausible because both criteria use output derivatives, while loss-based error weighting can alter a smaller subset of consequential selections. High overlap alone does not establish equivalent downstream behavior. The controlled HLS saliency comparison in Figure~\ref{fig:ablation}(a) fixes the schedule, calibration, and training protocol: the original single-run average is 89.25 for \method\ and 88.69 for the supervised loss-gradient variant. The fully matched comparisons in Table~\ref{tab:matched-criteria} provide complementary evidence across segmentation and regression.
\endgroup

\subsection{Are structural choices task- and model-dependent?}
\label{app:neworder-task-dependence}
\begin{figure}[H]
\centering
\includegraphics[width=\linewidth]{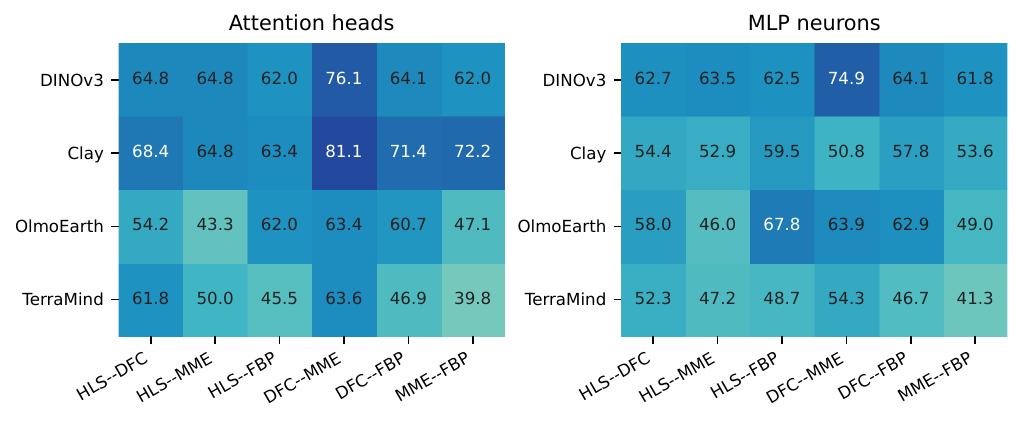}
\caption{Cross-task retained-set Jaccard (\%) for \method{},
shown separately by encoder and structure family. MME denotes MMEarth.}
\label{fig:neworder-task-dependence}
\end{figure}

\paragraph{Protocol.}
We next hold the pretrained encoder and scoring criterion fixed and compare
retained sets across downstream tasks. Each encoder contributes six unordered
task pairs. The full archive contains 240 unique comparisons: four encoders,
five scores, six task pairs, and two structure families.
Figure~\ref{fig:neworder-task-dependence} shows the 48 comparisons for
the \method{} output score.

\begin{table}[H]
\centering\small
\caption{Cross-task agreement of the static \method{} score. Values are mean Jaccard (\%) over six task pairs within each encoder.}
\label{tab:neworder-cross-task}
\setlength{\tabcolsep}{8pt}
\renewcommand{\arraystretch}{1.12}
\begin{tabular}{@{}lrr@{}}\toprule
Encoder & Attention & MLP \\ \midrule
DINOv3 & 65.65 & 64.91 \\
Clay & 70.23 & 54.83 \\
OlmoEarth & 55.12 & 57.92 \\
TerraMind & 51.27 & 48.43 \\
\bottomrule\end{tabular}
\end{table}

\paragraph{Result.}
Across encoders and task pairs, mean \method{} agreement is 60.57\% for heads
and 56.52\% for neurons. Magnitude is nearly invariant across tasks
(both family means round to 100.00\%), consistent with scoring pretrained
weights independently of data. The raw archive contains three Clay MLP
comparisons at 99.9837\%, so exact identity is not assumed.
Activation gives 71.10\% and 67.78\%; weighted gradient gives
59.00\% and 56.49\%; Taylor gives 48.80\% and 51.02\%.
Thus, data-dependent criteria select different subsets under different
task contexts, whereas the data-independent control is nearly unchanged.

\paragraph{Model dependence.}
The effect is not uniform across representations. Clay has the highest mean
cross-task head agreement (70.23\%), whereas DINOv3 has the highest neuron
agreement (64.91\%). TerraMind has lower agreement in both families
(51.27\% and 48.43\%). Even within Clay, heads and neurons differ substantially
(70.23\% versus 54.83\%). These results support reporting the interaction
between encoder, task, and structure family.

\subsection{How concentrated are the saliency distributions?}
\label{app:neworder-score-concentration}
\paragraph{Measurement.}
Raw score magnitudes have different scales across objectives and layers.
We therefore summarize nonnegative scores with the scale-invariant Gini
coefficient within each block and structure family. For sorted scores
$s_{(1)}\leq\cdots\leq s_{(n)}$, we compute
\begin{equation}
G=\frac{2\sum_{i=1}^{n}i s_{(i)}}{n\sum_{i=1}^{n}s_{(i)}}
-\frac{n+1}{n},
\end{equation}
with $G=0$ when all scores are zero. We first take the median across blocks
within each model--task context, then summarize the 16 context values.
This avoids conflating between-layer scale differences with within-layer
concentration, which is the relevant quantity for local pruning.

\begin{figure}[H]
\centering
\includegraphics[width=\linewidth]{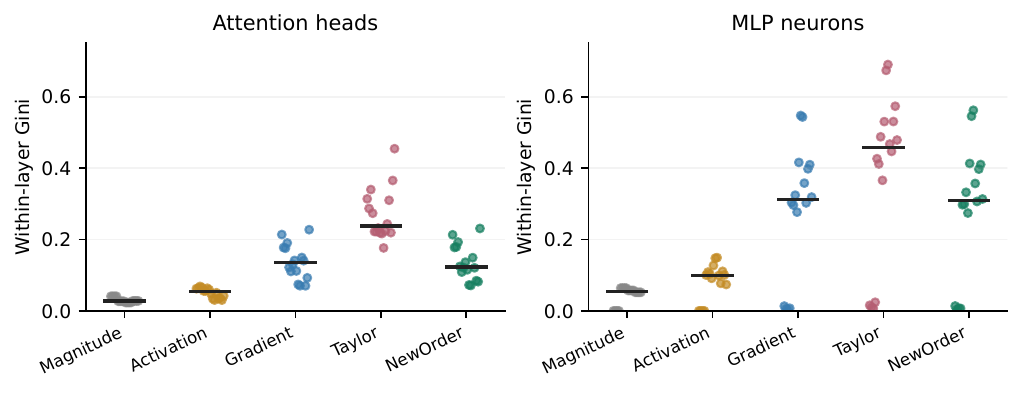}
\caption{Within-layer score concentration. Each point represents one
encoder--task context after taking its median across blocks; black bars
mark the median of the 16 contexts. Higher Gini indicates more concentrated scores.}
\label{fig:neworder-concentration}
\end{figure}
\begin{table}[H]
\centering\small
\caption{Median within-layer Gini across 16 contexts.}
\label{tab:neworder-gini}
\setlength{\tabcolsep}{8pt}
\renewcommand{\arraystretch}{1.12}
\begin{tabular}{@{}lrr@{}}\toprule
Score & Attention & MLP \\ \midrule
Magnitude & 0.028 & 0.055 \\
Activation & 0.054 & 0.100 \\
Gradient & 0.136 & 0.311 \\
Taylor & 0.238 & 0.457 \\
NewOrder & 0.123 & 0.310 \\
\bottomrule\end{tabular}
\end{table}

\paragraph{Result and interpretation.}
Magnitude has comparatively flat within-layer scores (median Gini 0.028
for heads and 0.055 for neurons). Taylor is more concentrated (0.238 and
0.457). The \method{} distribution resembles weighted gradient, especially
for neurons (0.310 versus 0.311).

\end{document}